\documentclass[10pt,twocolumn,letterpaper]{article}

\newcommand{\supp}[1]{the supplementary material}

\usepackage[pagenumbers]{cvpr}

\usepackage{algorithm}
\usepackage{algpseudocode}
\usepackage{placeins}

\usepackage{colortbl}
\usepackage{multirow}
\definecolor{evqbg}{HTML}{F7FBF6}
\definecolor{bestc}{HTML}{B03A2E}
\definecolor{winc}{HTML}{2E7D32}
\newcommand{\best}[2]{\textcolor{bestc}{\textbf{#1}}\drop{#2}}
\newcommand{\win}[1]{\textcolor{winc}{\textbf{#1}}}

\newcommand{\drop}[1]{\,{\scriptsize\color{red!60!black}$\downarrow$#1}}

\usepackage{titletoc}

\definecolor{cvprblue}{rgb}{0.21,0.49,0.74}
\usepackage[pagebackref,breaklinks,colorlinks,allcolors=cvprblue]{hyperref}

\def\confName{CVPR}
\def\confYear{2027}

\title{EvQuorum: Turning Detector Disagreement into Evidence for Event-Based Temporal Action Detection}

\author{Pablo Seijo Garc\'{\i}a$^{1}$ \quad Lorenzo Vaquero$^{2}$ \quad Berkant Aksoy$^{3}$\\
Xos\'{e} M. Pardo$^{1}$ \quad Antonio Rodr\'{\i}guez-S\'{a}nchez$^{1}$\\[4pt]
$^{1}$CiTIUS, Universidade de Santiago de Compostela, Spain \quad $^{2}$Fondazione Bruno Kessler, Italy\\
$^{3}$Hacettepe University, Turkey\\[4pt]
{\tt\small pablo.garcia.seijo@rai.usc.es, lvaquerootal@fbk.eu, berkantaksoykh@gmail.com,}\\
{\tt\small xose.pardo@usc.es, antoniojose.rodriguez@usc.es}
}

\begin{document}
\maketitle
\begin{abstract}

Event cameras record brightness changes with microsecond resolution and a wide dynamic range, which makes them well suited to detecting actions. Yet temporal action detection (TAD) on events has advanced much less than on RGB video, partly because few benchmarks are recorded with a physical event camera. Detectors built on different encoders and temporal architectures tend to find the same actions but disagree on their boundaries and confidence. We introduce Calibrated Quorum Fusion (CQF), a novel fusion strategy for TAD, where detectors' temporal disagreement is turned into improved temporal confidence. CQF calibrates the scores of every detector to a common scale, merges overlapping detections of the same class and scores each fused interval by how many detectors support it. Built on CQF, EvQuorum fuses the outputs of several different detectors, in two fusion stages. To evaluate it on real events, we introduce THUMOS14-DVS, an event-based version of the widely used THUMOS14 benchmark, whose videos were replayed on a monitor and recorded with a DVXplorer event camera, and annotated with the THUMOS14 and the denser MultiTHUMOS labels. To pretrain EvQuorum encoders on actions, we build EvKinetics-400 and EvKinetics-700, event-based versions of Kinetics matched to our physical camera. Across six benchmarks and with the same backbone encoder, EvQuorum outperforms the best individual detector by 7.6 points of average mAP on THUMOS14-DVS. Code and datasets will be made public upon acceptance.
\end{abstract}

\section{Introduction}
\label{sec:intro}

\begin{figure}[t]
  \centering
  \includegraphics[width=\linewidth]{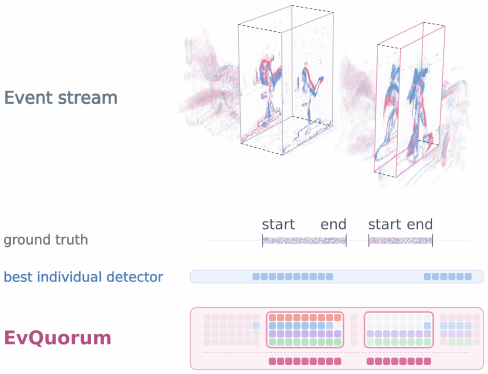}
  \caption{\textbf{A quorum of detectors.} The detectors of EvQuorum vote on each action, and CQF fuses their calibrated votes into one detection per action (bottom row), which is more accurate than the best individual detector.}
  \label{fig:teaser}
\end{figure}

Temporal action detection (TAD) aims to localize and classify actions in untrimmed recordings by predicting their temporal boundaries and distinguishing them from background activity~\cite{liberatori2026zeroshot,zhu2026decompose}.
In RGB video, progress has benefited from large-scale pretraining datasets such as Kinetics~\cite{kay2017kinetics,carreira2017i3d} and temporal localization benchmarks such as THUMOS14~\cite{idrees2017thumos}.
Event cameras offer a valuable alternative sensing modality, capturing brightness changes asynchronously with high temporal resolution and a wide dynamic range~\cite{gallego2022event}.
However, event-based TAD remains less explored, with few benchmarks available for evaluating temporal localization on real event-camera recordings.

Existing event-action datasets, including DVS128 Gesture~\cite{amir2017dvsgesture} and Bullying10K~\cite{dong2023bullying10k}, target action recognition rather than temporal localization.
Temporal localization on physical event recordings has focused on specialized scenarios such as penguin activity~\cite{hamann2024retag} and fall detection~\cite{tcyb2022fall}. Simulated datasets such as the concurrent Event ActivityNet~\cite{hong2026eventactivitynet} broaden the range of available actions, but simulated events differ from those of a physical sensor~\cite{stoffregen2020simtoreal},  so results on them do not show how a detector behaves on real event streams. Simulation remains useful for scale, however, and we therefore keep Event ActivityNet as a complementary benchmark, alongside the physical recordings that are the core of our evaluation.
Consequently, there remains a need for multi-class TAD benchmarks recorded using real event cameras.

This work examines two premises underlying effective TAD in event streams. First, domain-matched, large-scale event-video pretraining provides more effective representations than RGB or static event-image pretraining. Second, combining complementary representations learned by independently fine-tuned encoders with heterogeneous temporal action detectors improves detection accuracy and robustness beyond what individual detectors can achieve. Architecturally diverse detectors may identify the same action instances while disagreeing on their boundaries and confidence scores.
Such diversity provides complementary evidence, but also complicates aggregation, particularly when scores are poorly calibrated~\cite{kuzucu2024oncalibration}.

While confidence-weighted fusion of overlapping detections has been explored in object detection~\cite{solovyev2021wbf,oksuz2023mocae}, we extend it to event-based TAD with \textbf{Calibrated Quorum Fusion (CQF)}, a novel method for fusing the temporal detections of several action detectors. Building on CQF, we present \textbf{EvQuorum}, an ensemble framework for event-based action detection.
In EvQuorum, each of the four encoders feeds a block of three detectors.
CQF puts the scores of all detectors on a common scale, favors the actions that several detectors find, and sets their start and end from the detections that agree (\cref{fig:teaser}).
To enable a systematic evaluation on physically recorded event streams, we further introduce \textbf{THUMOS14-DVS}, an event-based counterpart of the THUMOS14 benchmark~\cite{idrees2017thumos}.
Following established data acquisition protocols~\cite{orchard2015nmnist,li2017cifar10dvs,kim2021nimagenet}, we construct the dataset by replaying THUMOS14 videos on a monitor and recording the displayed content using a physical event camera.
The resulting recordings preserve the original THUMOS14 annotations for 20 action classes and also support the denser MultiTHUMOS annotations~\cite{yeung2018multithumos}, which span 65 classes and include shorter, frequently overlapping action instances.
We evaluate EvQuorum on six datasets, five recorded with physical event cameras and one simulated, where it outperforms every individual detector.
On THUMOS14-DVS, it achieves \textbf{52.4\% average mAP} compared with 44.8\% for TriDet~\cite{shi2023tridet}, the strongest individual detector under shared event pretraining.
It also outperforms the strongest such baseline on MultiTHUMOS-DVS (36.3\% vs.\ 27.2\%), EventPenguins~\cite{hamann2024retag} (75.3\% vs.\ 73.1\%), DVS128 Gesture~\cite{amir2017dvsgesture} (98.5\% vs.\ 96.3\%) Bullying10K~\cite{dong2023bullying10k} (99.4\% vs.\ 98.7\%) and Event ActivityNet~\cite{hong2026eventactivitynet} (24.9\% vs.\ 16.7\%).
In summary, our main contributions are:
\begin{itemize}
    \item THUMOS14-DVS, a benchmark of 413 videos acquired with a physical event camera, preserving the temporal annotations of THUMOS14 and MultiTHUMOS. We will release the dataset and its annotations.
    \item EvKinetics-400 and EvKinetics-700, simulated event versions of Kinetics matched to a physical event camera, on which pretraining improves detection over RGB and event-image initializations.
    \item Calibrated Quorum Fusion (CQF), a novel fusion of overlapping predictions whose calibration lets detectors be swapped without retuning (see \supp{sec:supp-ablation}).
    \item EvQuorum, a TAD framework leveraging CQF that exploits complementary predictions from diverse detectors through a hierarchical fusion strategy.
\end{itemize}

\section{Related Work}
\label{sec:related}

Action detection in event streams draws on both a mature and an emerging field. Temporal action localization has developed over the past decade around RGB video, whereas event-based vision is still building its first datasets and models. These fields meet through datasets adapted from RGB video and methods designed for event cameras, providing the foundations for our dataset and EvQuorum.

\noindent \textbf{Action interval detection.} Temporal action localization identifies the start and end times
of each action in an untrimmed video. The task became established in RGB video through benchmarks such as THUMOS14~\cite{idrees2017thumos}, ActivityNet~\cite{caba2015activitynet} or MultiTHUMOS~\cite{yeung2018multithumos}, which rank methods by their mAP at several tIoU thresholds. These methods have evolved from two-stage approaches, which first propose segments and then classify them~\cite{lin2018bsn,zhao2017ssn,gao2018ctap}, to single-stage detectors that jointly predict action classes and temporal boundaries. These detectors differ in their temporal modeling strategies: TE-TAD uses DETR-style queries~\cite{kim2024tetad}, TriDet employs a boundary distribution head~\cite{shi2023tridet}, and TemporalMaxer relies on max pooling~\cite{tang2023temporalmaxer}. End-to-end training~\cite{liu2024adatad} and unified benchmarks~\cite{liu2025opentad} have pushed them further. All of them extract features with backbones designed for RGB video, such as I3D~\cite{carreira2017i3d} or TSN~\cite{wang2016tsn}. On event cameras, few datasets address temporal action localization; most focus on action recognition, including
DVS128 Gesture~\cite{amir2017dvsgesture}, Bullying10K~\cite{dong2023bullying10k}, HARDVS~\cite{wang2024hardvs} and CeleX-HAR~\cite{wang2024celexhar}. The few datasets with temporal annotations focus on a single behavior~\cite{hamann2024retag} or frame-level anomaly detection~\cite{qian2025ucfcrimedvs}, or are simulated~\cite{hong2026eventactivitynet}.

\noindent \textbf{From RGB videos to event streams.} Given the scarcity of labeled event datasets, existing RGB data have been transferred to the event domain in two main ways. The first converts RGB frames into events using simulators such as Video to Events~\cite{gehrig2020video2events}, v2e~\cite{hu2021v2e} and V2V~\cite{lou2025v2v}. These simulators have produced event versions of RGB datasets~\cite{lin2021esimagenet,hong2026eventactivitynet}. However, simulated and real sensor data differ substantially, and this domain gap degrades the performance of models trained on simulated data when applied to real-world recordings~\cite{stoffregen2020simtoreal}. The second approach avoids this mismatch by displaying images or videos on a monitor in front of a real event camera, which captures the events directly. This established procedure has been used to convert image datasets into event-based datasets~\cite{orchard2015nmnist,li2017cifar10dvs,kim2021nimagenet}.

\noindent \textbf{Event-based action recognition.} Event-based action recognition models typically convert the event stream into dense representations, such as event frames or voxel grids~\cite{gallego2022event,gehrig2019est}, which can be processed by conventional image backbones. These encoders are trained from scratch, initialized with ImageNet weights~\cite{deng2009imagenet}, or pretrained on event representations of ImageNet using supervised or self-supervised learning~\cite{kim2021nimagenet,yang2023ecdp,klenk2024mem}. However, pretraining relies on events generated from static images rather than videos, providing no exposure to temporal action patterns.

Temporal localization on events has so far been explored in very specific settings. reTAG~\cite{hamann2024retag} detects a single penguin behavior, Chen \etal~\cite{tcyb2022fall} localize falls, and the UCF-Crime-DVS baseline~\cite{qian2025ucfcrimedvs} scores frames for anomalies. A more general approach can draw on ensembles, which improve performance when their members make complementary errors~\cite{lakshminarayanan2017deep,fort2019deep}. In object detection, MoCaE~\cite{oksuz2023mocae} calibrates ensemble members to make their detection scores comparable, while WBF~\cite{solovyev2021wbf} merges overlapping bounding boxes through confidence-weighted averaging.

\section{Method}
\label{sec:method}

\begin{figure*}[t]
  \centering
  \includegraphics[width=\linewidth]{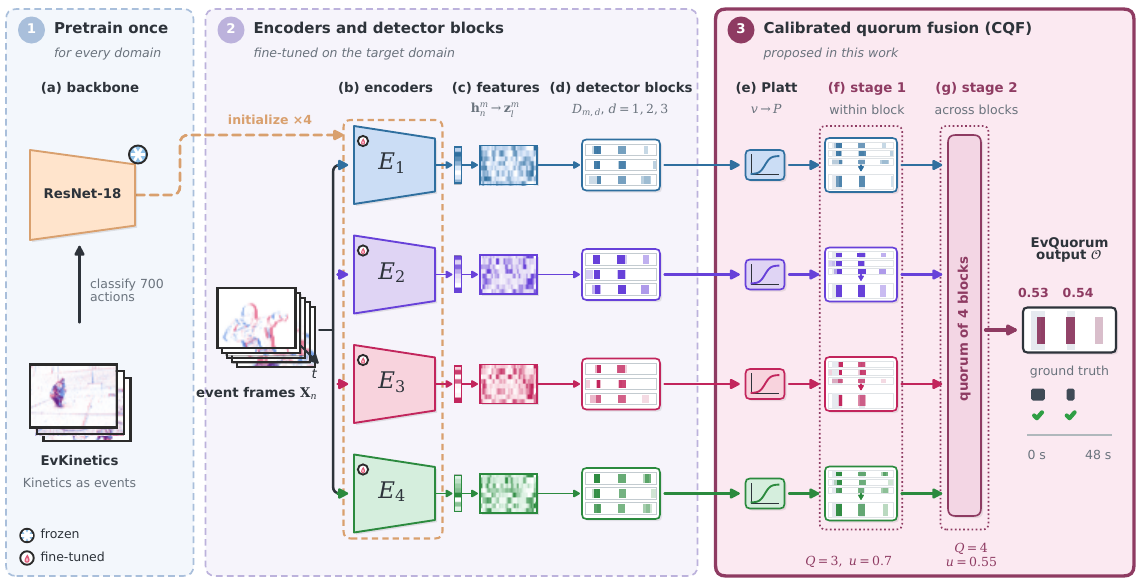}
    \caption{\textbf{Overview of EvQuorum.} (a)~A pretrained ResNet-18 initializes (b)~four fine-tuned encoders, whose (c)~temporal features feed (d)~three detectors each. CQF (e)~calibrates the scores and fuses the detections (f)~within and (g)~across blocks.}
  \label{fig:overview}
\end{figure*}

We introduce \textbf{EvQuorum} (\cref{fig:overview}), a quorum-based ensemble that combines the outputs of multiple detectors for temporal action localization in event streams. In the following, we describe its architecture and operation in detail.

In EvQuorum, the event stream is first transformed into event frames (\cref{sec:representation}), four encoders turn them into embeddings that are aggregated into temporal features to feed four detector blocks (\cref{sec:members}) each containing three different detectors. \textbf{Calibrated Quorum Fusion (CQF)} then calibrates their detection hypotheses and fuses them into a single set of detections. CQF is based on a two-stage temporal interval fusion, applying Weighted Boxes Fusion (WBF)~\cite{solovyev2021wbf}, originally designed to combine bounding boxes in object detection, adapted here to temporal intervals, with a score that grows with the number of detectors supporting an action.

\subsection{Event representation and encoders}
\label{sec:representation}

An event is represented by $e_k=(\mathbf{x}_k,t_k,p_k)$, where $k$ indexes the events, $\mathbf{x}_k=(x_k,y_k)$ is the
pixel location, $t_k$ the timestamp and $p_k\in\{-1,+1\}$ the polarity. An event is triggered whenever the change
$\Delta L$ in the log-intensity $L$ at that pixel reaches the contrast threshold $\theta$~\cite{gallego2022event},
\begin{equation}
  \Delta L(\mathbf{x}_k,t_k)=p_k\,\theta.
  \label{eq:event}
\end{equation}
An event camera outputs a continuous stream $\mathcal{E}=\{e_k\}_{k=1}^N$ of events. Given the spatial sparsity and temporal asynchrony of event streams, they are typically converted into dense tensor representations to enable compatibility with conventional vision architectures. In our approach, events are quantized and aggregated over successive time windows of $\Delta t=1/30$\,s, indexed by $n$, into two event-count images~\cite{gehrig2019est}, $B^{+}_n$ for positive events and $B^{-}_n$ for negative ones,
\begin{equation}
  B^{\pm}_n(\mathbf{x})=\sum_{e_k\in\mathcal{E}^{\pm}_n}\delta(\mathbf{x}-\mathbf{x}_k),
  \label{eq:bins}
\end{equation}
\begin{equation}
  \mathcal{E}^{\pm}_n=\{e_k\in\mathcal{E}:p_k=\pm1,\ t_k\in[n\,\Delta t,(n+1)\,\Delta t)\},
  \label{eq:binset}
\end{equation}
where $\mathcal{E}^{\pm}_n$ denotes the set of events of each polarity within window $n$, and $\delta$ is the Kronecker delta. Finally, the original event stream is quantized into a sequence of temporal event frames, each represented as a three-channel image-like tensor $\mathbf{X}_n=[B^{+}_n,B^{-}_n,B^{+}_n+B^{-}_n]\in\mathbb{R}^{H\times W\times 3}$.

Our model uses four encoders $E_m$, with $m\in\{1,\dots,4\}$, each based on a pretrained ResNet-18 backbone independently fine-tuned on the target domain (\cref{fig:overview}a--b). They map event frames $\mathbf{X}_n$ to 512-dimensional embeddings through global average pooling:
\begin{equation}
  \mathbf{h}^m_n=E_m(\mathbf{X}_n)\in\mathbb{R}^{512}.
  \label{eq:encoder}
\end{equation}
Each encoder is fine-tuned independently to encourage diversity in the resulting latent representations.

\subsection{Temporal features and detectors}
\label{sec:members}
Each event frame represents events accumulated over a $33.3$\,ms time window, whereas an action typically spans several seconds. To capture temporal context beyond individual frames, embeddings from successive event frames are aggregated into temporal features. Each detector then uses these features to independently predict temporal action intervals and their corresponding classes.

\noindent \textbf{Temporal features.} Frame embeddings are turned into a sequence of temporal features indexed by $l$ (\cref{fig:overview}c) by averaging, normalization, dimensionality reduction and rectification. Feature $l$ is centered on the event frame $n_l=\lfloor(l+\tfrac12)\,T/\Delta t\rfloor$, where $T$ is the temporal stride between consecutive features.
Each temporal feature combines two averages, which capture complementary information within windows defined by their radius $r$ in event frames: $r=30$, a window of 61 event frames (around 2\,s) provides context, while $r=8$, a window of 17 event frames (around 0.5\,s) preserves the finer temporal details relevant to short-duration actions~\cite{liu2022e2etad}; other window pairs are compared in \supp{sec:supp-windows}.
Embeddings from encoder $m$ and for feature $l$ are first averaged to meet the detectors' fixed input-size requirements,
\begin{equation}
  \bar{\mathbf{h}}^m_l(r)=\frac{1}{2r+1}\sum_{n=n_l-r}^{n_l+r}\mathbf{h}^m_n,
  \label{eq:avg}
\end{equation}
and the resulting feature vectors are then normalized:
\begin{equation}
  s^m_r=\sqrt{\tfrac{1}{512}\,\mathbb{E}_l\big\|\bar{\mathbf{h}}^m_l(r)-\boldsymbol{\mu}^m_r\big\|^2},
  \label{eq:scale}
\end{equation}
\begin{equation}
  \widetilde{\mathbf{h}}^m_l(r)=\frac{\bar{\mathbf{h}}^m_l(r)-\boldsymbol{\mu}^m_r}{s^m_r},
  \label{eq:standardize}
\end{equation}
where $\boldsymbol{\mu}^m_r$ and $s^m_r$ are the mean and standard deviation over all training video time steps for each dataset.

The two normalized averages, one per radius $r$, are concatenated into a 1024-dimensional vector, twice the dimensionality of the detector input. An encoder-specific projection layer therefore maps this vector to 512 dimensions through a linear transformation followed by an activation function,

\begin{equation}
\mathbf{z}^m_l=f\Big(\mathbf{W}_m\big[\widetilde{\mathbf{h}}^m_l(30)\,\|\,\widetilde{\mathbf{h}}^m_l(8)\big]+\mathbf{b}_m\Big),
  \label{eq:features}
\end{equation}
where $\|$ denotes concatenation, $\mathbf{W}_m\in\mathbb{R}^{512\times1024}$ and $\mathbf{b}_m\in\mathbb{R}^{512}$ are the weights and bias of the transformation, and $f$ is the activation function. Each $\mathbf{z}^m_l$ is thus a 512-dimensional temporal feature that describes the temporal context around event frame $n_l$. $\mathbf{W}_m$ and $\mathbf{b}_m$ are obtained as described next.

\noindent \textbf{Detector blocks.}
Each sequence $\mathbf{Z}^m=(\mathbf{z}^m_0,\mathbf{z}^m_1,\dots)$ feeds a block of action detectors $D_{m,d}$, $d\in\{1,2,3\}$ (\cref{fig:overview}d).
Any temporal action detector that produces scored temporal intervals can be integrated in detector blocks. In our experiments, we selected three detectors: TE-TAD~\cite{kim2024tetad}, TemporalMaxer~\cite{tang2023temporalmaxer} and TriDet~\cite{shi2023tridet}.
The parameters $\mathbf{W}_m$ and $\mathbf{b}_m$ of each projection layer in \cref{eq:features} are learned jointly with those of the corresponding detectors. $f$ is ReLU, and each detector keeps the loss functions and training procedure of its original work. No additional hyperparameters are tuned. Each detector outputs a set of detections,
\begin{equation}
  \mathcal{D}_{m,d}=D_{m,d}(\mathbf{Z}^m)=\{(\hat t^s_j,\hat t^e_j,\hat c_j,v_j)\}_{j\in\mathcal{J}_{m,d}},
  \label{eq:detections}
\end{equation}
where $\mathcal{J}_{m,d}$ denotes the set of indices of detections produced by $D_{m,d}$. Each detection is associated with a predicted class $\hat c_j\in\{1,\dots,C\}$, a raw score $v_j$, and a temporal interval $I_j=[\hat t^s_j,\hat t^e_j]$, where  $\hat t^s_j$ and $\hat t^e_j$ denote its start and end times, respectively. Every detector therefore localizes and classifies actions, although their approaches to do so differ. For instance, TemporalMaxer and TriDet predict, at each temporal feature location, a score for each action class and the temporal distances to the action boundaries, whereas TE-TAD, a transformer-based detector, directly decodes a fixed set of candidate intervals along with their class scores. Each score exceeding the detector's threshold generates a separate detection, allowing a single detector to report multiple actions at the same temporal location.

\subsection{Calibrated Quorum Fusion (CQF)}
\label{sec:fusion}
To combine the outputs of individual detectors, two issues must be addressed. First, the same action may be detected by multiple detectors, resulting in different action intervals with slightly different temporal boundaries. Second, the raw scores from different detectors cannot be compared directly as they are not at the same scale. We propose CQF to address both issues through two successive steps: 1) calibrating the scores produced by each detector, and 2) merging overlapping intervals, accumulating their score values (\cref{fig:overview}e--g).

\noindent \textbf{Calibration.} Since raw scores from different detectors are not directly comparable, CQF first maps them to probabilities on a common scale using Platt scaling~\cite{platt1999} (\cref{fig:overview}e), which requires only one pair of parameters per detector. As a result, rescaling the raw scores of a detector leaves the fusion unchanged (see \supp{sec:supp-ablation}). Each detection
generated by $D_{m,d}$, with raw score $v_j$, is assigned a probability
\begin{equation}
  P_j=g(v_j;\alpha_{m,d},\beta_{m,d}),
  \label{eq:platt}
\end{equation}
\begin{equation}
  g(v;\alpha,\beta)=\frac{1}{1+\exp(\alpha\log v+\beta)},
  \label{eq:plattfn}
\end{equation}
where $g$ is the Platt scaling function and $\alpha_{m,d}$ and $\beta_{m,d}$ are the parameters of $D_{m,d}$,
fitted as described in \cref{sec:training}.
Calibration thus turns the detections $\mathcal{D}_{m,d}$ of each detector into calibrated detections $\widehat{\mathcal{D}}_{m,d}=\{(\hat t^s_j,\hat t^e_j,\hat c_j,P_j)\}_{j\in\mathcal{J}_{m,d}}$.

\noindent \textbf{Interval fusion.} Once calibrated, detections are merged with an adaptation of WBF~\cite{solovyev2021wbf} to temporal intervals. Only detections of the same class are merged, so two different actions at the same time remain as two detections. Given a set $\mathcal{M}$ of calibrated detections,
CQF processes them in decreasing order of probability. The first detection opens a fused interval $I_F$. Each following detection joins the existing fused interval of its class with the highest temporal IoU (tIoU) if this value reaches a threshold $u$; otherwise, it opens a new one. Each detection in $\mathcal{M}$ thus ends up in exactly one fused interval $I_F$, and we denote by $\mathcal{M}_F\subseteq\mathcal{M}$ the detections merged into it. After each merge, the boundaries of $I_F$ are updated as probability-weighted averages,
\begin{equation}
  \hat t^{s}_F=\frac{\sum_{j\in\mathcal{M}_F}P_j\,\hat t^{s}_j}{\sum_{j\in\mathcal{M}_F}P_j},
  \label{eq:wbf}
\end{equation}
and likewise for the end $\hat t^{e}_F$. Once all detections have been processed, each fused interval receives a score
\begin{equation}
  q_F=\frac{1}{Q}\sum_{j\in\mathcal{M}_F}P_j,
  \label{eq:wbfscore}
\end{equation}
where $Q$ is the number of detectors, or of detector blocks in the second stage, whose detections are fused.

From now on, $\operatorname{TF}(\mathcal{M};Q,u)$ denotes the resulting fused detections, each with its boundaries, class and score $q_F$, so they can be fused again with $q_F$ in place of $P_j$. Because a detector can contribute more than one detection to the same fused interval, $q_F$ can exceed 1, so detections are ranked by support rather than by probability.

\noindent \textbf{Two stages.} The three detectors of a block read the same temporal features, so they tend to find the same actions with close intervals. Fusing all twelve detectors at once would count these near-copies as independent votes. CQF therefore fuses in two stages. The first stage (\cref{fig:overview}f) merges the three detectors of each block $m$ into a single output, with a strict threshold so that only detections with nearly the same boundaries are merged into fused detections $\mathcal{B}_m$:
\begin{equation}\mathcal{B}_m=\operatorname{TF}\big(\widehat{\mathcal{D}}_{m,1}\cup\widehat{\mathcal{D}}_{m,2}\cup\widehat{\mathcal{D}}_{m,3};\ Q=3,\ u=0.7\big).
  \label{eq:stage1}
\end{equation}
The second stage (\cref{fig:overview}g) fuses the four blocks in the same way, where each interval from the first stage is weighted by its score $q_F$. Blocks fed by different encoders may shift the start and end of the same action, so this stage uses a looser threshold:
\begin{equation}
    \mathcal{O}=\operatorname{TF}\big(\mathcal{B}_1\cup\mathcal{B}_2\cup\mathcal{B}_3\cup\mathcal{B}_4;\ Q=4,\ u=0.55\big),
  \label{eq:stage2}
\end{equation}
where $\mathcal{O}$ is the output of EvQuorum. Each block thus casts one vote, so the final score reflects agreement across encoders rather than near-copies within a block (pseudocode in \supp{sec:supp-cqf}).

\subsection{Training}
\label{sec:training}
\label{sec:evkinetics}

EvQuorum is trained in successive stages, each stage building on the output of the previous one: the backbone, the encoders, and the detectors with their projection layers and calibration. The fusion has no learned parameters, and \supp{sec:supp-implementation} gives full details.

The backbone (\cref{fig:overview}a) is initialized from ImageNet~\cite{deng2009imagenet} and trained for action recognition on EvKinetics clips (\cref{sec:evkinetics-data}).
Each encoder is initialized with the backbone weights and fine-tuned on the target domain using
a new classification head covering the domain's action classes and an additional background class.
The four encoders are fine-tuned for 4 and 12 epochs, with two different random seeds, which allows for varying initialization parameters and sample order.

Platt scaling must be fitted on detections from videos the detector was not trained on. To this end, we use 5-fold cross-validation, training each detector five times, each time leaving out one fifth of the training videos and running it on them. On these held-out detections, the parameters of detector $(m,d)$ are fitted by logistic regression:
\begin{equation}
  (\alpha_{m,d},\beta_{m,d})=\operatorname*{arg\,min}_{\alpha,\beta}\ \mathcal{L}_{m,d}(\alpha,\beta),
  \label{eq:plattfit}
\end{equation}
\begin{equation}
  \mathcal{L}_{m,d}(\alpha,\beta)=\sum_{j}\operatorname{BCE}\big(g(v_j;\alpha,\beta),\,y_j\big)+\lambda\alpha^2,
  \label{eq:plattloss}
\end{equation}
where $j$ runs over the held-out detections of detector $(m,d)$, $v_j$ is its raw score, BCE is the binary cross-entropy, $g$ is the Platt scaling of \cref{eq:plattfn}, $y_j=1$ if detection $j$ is a true positive at tIoU 0.5 and $y_j=0$ otherwise, and $\lambda$ weights a penalty on large values of $\alpha$, set as in \supp{sec:supp-implementation}.

\begin{figure*}[t]
  \centering
  \includegraphics[width=\linewidth]{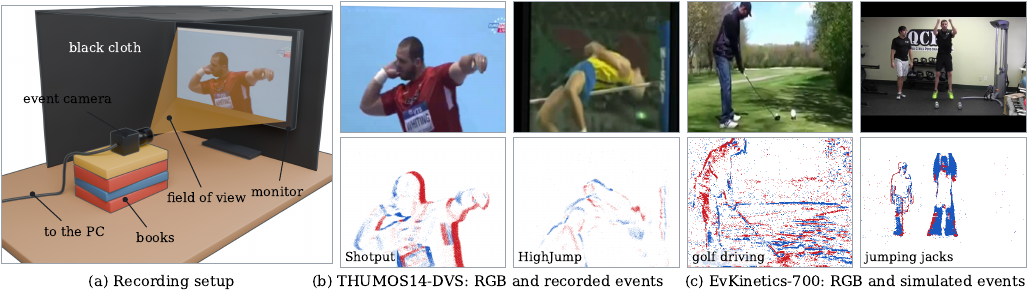}
  \caption{\textbf{THUMOS14-DVS and EvKinetics datasets.} (a) THUMOS14-DVS recording setup, with an event camera facing a monitor that plays each THUMOS14 video, both under a black cloth. (b) Two THUMOS14 test videos in RGB (top) and their recorded events over four event frames of 1/30\,s (bottom). (c) Two EvKinetics-700 clips in RGB (top) and their simulated events (bottom). Positive- and negative-polarity events are shown in red and blue, respectively.}
  \label{fig:datasets}
\end{figure*}

\section{Datasets}
\label{sec:datasets}

\begin{table}[t]
  \centering
  \footnotesize
  \setlength{\tabcolsep}{3pt}
  \resizebox{\linewidth}{!}{%
  \begin{tabular}{lcrrcc}
    \toprule
    Dataset & Source & Classes & Videos & Format & Use \\
    \midrule
    EvKinetics-400 (ours) & Sim. & 400 & 259,280 & Trim. & Pretr. \\
    EvKinetics-700 (ours) & Sim. & 700 & 569,435 & Trim. & Pretr. \\
    THUMOS14-DVS (ours) & Real & 20 & 413 & Untrim. & TAD \\
    MultiTHUMOS-DVS (ours) & Real & 65 & 413 & Untrim. & TAD \\
    \midrule
    DVS128 Gesture~\cite{amir2017dvsgesture} & Real & 11 & 122 & Untrim. & TAD \\
    Bullying10K~\cite{dong2023bullying10k} & Real & 10 & 10,000 & Trim. & TAD \\
    EventPenguins~\cite{hamann2024retag} & Real & 1 & 24 & Untrim. & TAD \\
    Event ActivityNet Small~\cite{hong2026eventactivitynet} & Sim. & 200 & 667 & Untrim. & TAD \\
    \bottomrule
  \end{tabular}}
  \caption{\textbf{Event datasets used in this work.} Real and Sim.\ mark events recorded with an event camera or converted from video, respectively. TAD stands for temporal action detection. Bullying10K clips are concatenated into sequences of 10.}
  \label{tab:datasets}
\end{table}

This work also presents two datasets for action detection and recognition: 1) THUMOS14-DVS based on THUMOS14~\cite{idrees2017thumos} and MultiTHUMOS~\cite{yeung2018multithumos}, and 2) EvKinetics based on Kinetics~\cite{kay2017kinetics}. Link will be provided here upon acceptance.

\subsection{THUMOS14-DVS}
\label{sec:thumos-events}
We created THUMOS14-DVS by recording the 413 videos from THUMOS14
with a DVXplorer event camera of $640\times480$ pixels, using the setup shown in \cref{fig:datasets}a, following previous work~\cite{orchard2015nmnist,li2017cifar10dvs,kim2021nimagenet}.
Each video is played full screen at its native frame rate, the camera runs at low bias sensitivity, and a background-activity filter of 1\,ms removes isolated events, so the remaining events follow the content of the videos (\cref{fig:datasets}b); \supp{sec:supp-recording} gives the full recording protocol. The recordings contain 24.6 hours of events aligned with the THUMOS14 labels, with 6,365 action instances of 20 classes. With the MultiTHUMOS labels, which we call MultiTHUMOS-DVS, the recordings contain 38,690 instances (shorter and often overlapping in time) of 65 classes.

THUMOS14 annotations are not temporally aligned with the recorded events, as each recording starts before video playback. Without using labels, we identify the active span as the interval between the first and last event frames whose smoothed event rate exceeds 15\% of the median rate. Each annotated time $t$ is mapped to $t_0 + s\,t$, where $t_0$ is the start of the active span and $s$ is the ratio of its duration to the full video duration. This procedure aligns both THUMOS14 and MultiTHUMOS annotations with the event recordings, with a median scale $s$ of 1.0001 over the 413 videos (see \supp{sec:supp-recording}).

\subsection{EvKinetics}
\label{sec:evkinetics-data}
As THUMOS14 contains just 413 videos (200 used for training), we create EvKinetics-400 and EvKinetics-700 to be used for pretraining, as is common for RGB video detectors~\cite{carreira2017i3d}. We convert Kinetics-400 and Kinetics-700 to events with the V2V simulator~\cite{lou2025v2v}, whose contrast threshold $\theta$ (\cref{eq:event}) is matched to DVXplorer recordings from the THUMOS14-DVS training set, so that the properties of events used for training match those of real event recordings~\cite{stoffregen2020simtoreal}. EvKinetics-400 and EvKinetics-700 contain 259,280 and 569,435 clips, respectively; \supp{sec:supp-evkinetics} gives the simulator settings needed to regenerate them.

\begin{table*}[!t]
  \centering
  \caption{\textbf{Temporal action detection on six event datasets.} Average mAP (\%) over tIoU 0.3--0.7 on the test split (validation for Event ActivityNet). EvK-400 and EvK-700 denote backbones pretrained on EvKinetics-400 and EvKinetics-700, and ATSN the backbone of reTAG. \textcolor{winc}{\textbf{Green}}: EvQuorum (EvK-700); \textcolor{bestc}{\textbf{red}}: best individual detector for each dataset. Red arrows give the drop with respect to EvQuorum (EvK-700). $^\dagger$reTAG with our temporal features.}
  \label{tab:datasets-methods}
  \setlength{\tabcolsep}{3.5pt}
  \renewcommand{\arraystretch}{1.1}
  \resizebox{\textwidth}{!}{%
  \begin{tabular}{ll ccccc c >{\hspace{6pt}}c<{\hspace{6pt}}}
    \toprule
    & & \multicolumn{5}{c}{Physical event camera} & Simulated & \\
    \cmidrule(lr){3-7}\cmidrule(lr){8-8}
    Method & Backbone & THUMOS14-DVS & MultiTHUMOS-DVS & EventPenguins & DVS128 Gesture & Bullying10K & Event ActivityNet & Avg. \\
    \midrule
    reTAG~\cite{hamann2024retag}               & ATSN    & 5.5  & 3.2  & 55.4 & 45.9 & 37.7 & 3.8  & 25.3 \\
    reTAG$^\dagger$                            & EvK-700 & 10.4 & 5.8  & 42.8 & 44.4 & 41.7 & 5.0  & 25.0 \\
    TE-TAD~\cite{kim2024tetad}                 & EvK-700 & 42.8 & 26.4 & 63.5 & \best{96.3}{2.2} & 97.5 & 16.1 & 57.1 \\
    ActionFormer~\cite{zhang2022actionformer}  & EvK-700 & 43.9 & 25.3 & \best{73.1}{2.2} & 94.0 & 98.5 & 15.8 & 58.4 \\
    TemporalMaxer~\cite{tang2023temporalmaxer} & EvK-700 & 43.1 & 23.8 & 69.6 & 93.6 & 98.4 & 13.4 & 57.0 \\
    TriDet~\cite{shi2023tridet}                & EvK-700 & \best{44.8}{7.6} & \best{27.2}{9.1} & 72.4 & 96.0 & \best{98.7}{0.7} & \best{16.7}{8.2} & \best{59.3}{5.2} \\
    \specialrule{\lightrulewidth}{2pt}{0pt}
    \rowcolor{evqbg}
     & EvK-400 & 50.8\drop{1.6} & 35.7\drop{0.6} & 74.3\drop{1.0} & 98.1\drop{0.4} & 99.4 & 21.1\drop{3.8} & 63.2\drop{1.3} \\
    \rowcolor{evqbg}
    \multirow{-2}{*}{\textbf{EvQuorum (ours)}} & \textbf{EvK-700} & \win{52.4} & \win{36.3} & \win{75.3} & \win{98.5} & \win{99.4} & \win{24.9} & \win{64.5} \\
    \specialrule{\heavyrulewidth}{0pt}{0pt}
  \end{tabular}}
\end{table*}

\section{Experiments}
\label{sec:experiments}

We compare EvQuorum with five methods on six datasets under a shared backbone, and provide an ablation study.

\subsection{Experimental setup}
\label{sec:setup}

We evaluate EvQuorum on six event datasets (\cref{tab:datasets}): (1)~THUMOS14-DVS,
413 recordings with 20 action classes (\cref{sec:thumos-events}); (2)~MultiTHUMOS-DVS, the same recordings with the 65 denser and overlapping classes; (3)~EventPenguins~\cite{hamann2024retag}, 24 untrimmed recordings of a penguin colony with a single action; (4)~DVS128 Gesture~\cite{amir2017dvsgesture}, 122 untrimmed recordings of 11 hand gestures; (5)~Bullying10K~\cite{dong2023bullying10k}, 10,000 clips of 10 actions, which we concatenate into sequences of ten; and (6)~Event ActivityNet Small~\cite{hong2026eventactivitynet}, 667 untrimmed videos of 200 classes with simulated events. We keep the standard training and test splits for each dataset, which for THUMOS14-DVS and MultiTHUMOS-DVS consist of 200 training videos, the rest for evaluation. Event ActivityNet has no public test annotations, so we follow its authors and train on its training split and evaluate on its validation split. To compare detectors rather than features, all of them share the EvKinetics-700 backbone, the larger of our two pretrainings, and reTAG is also evaluated with its original ATSN backbone.

\subsection{Results}
\label{sec:results-thumos}

\cref{tab:datasets-methods} compares EvQuorum against reTAG~\cite{hamann2024retag}, TE-TAD~\cite{kim2024tetad}, ActionFormer~\cite{zhang2022actionformer}, TemporalMaxer~\cite{tang2023temporalmaxer}, and TriDet~\cite{shi2023tridet}. We also include reTAG~\cite{hamann2024retag} with its original ATSN backbone. EvQuorum performs better with EvKinetics-700 than with EvKinetics-400 on five datasets and equally on Bullying10K (per-tIoU results in \supp{sec:supp-tiou}).

Regardless of the backbone, EvQuorum outperforms all detectors across all datasets, improving the average mAP over the second-best method, TriDet, by 3.9 points with EvKinetics-400 and 5.2 with EvKinetics-700. The gap is even larger on THUMOS14-DVS (7.6 points) and on MultiTHUMOS-DVS, the most challenging dataset for all methods, where EvQuorum outperforms TriDet by 9.1 points (36.3 vs.\ 27.2), and on the simulated Event ActivityNet (8.2 points). On EventPenguins (second best ActionFormer), DVS128 Gesture (second best TE-TAD) and Bullying10K (second best TriDet) the gains are smaller, because mAP scores are already close to the maximum achievable value.
reTAG consistently achieves the lowest performance, as it was designed to detect a single action.

Published results on EventPenguins~\cite{hamann2024retag}, Bullying10K~\cite{dong2023bullying10k} and Event ActivityNet~\cite{hong2026eventactivitynet} use different metrics or settings from those reported in \cref{tab:datasets-methods}. Using the same evaluation metrics as in the published results, EvQuorum achieves an mAP of 78.2 on EventPenguins, compared with the 58.0 reported for reTAG. The largest gaps were observed in the night (EvQuorum 90.5 vs.\ reTAG's 62.0) and precipitation scenarios (EvQuorum 65.9 vs.\ reTAG's 37.0). On Bullying10K, using the same evaluation protocol and data split as in the original study, EvQuorum achieves a top-1 accuracy of 97.2\%, compared with 73.6\% for X3D. On Event ActivityNet, EvQuorum (24.9) also exceeds the best published event-only (22.5) and RGB (24.2) models. The supplementary material breaks down EventPenguins by recording condition, and \supp{sec:supp-recognition} gives the recognition results.

\begin{table}[t]
  \centering
  \caption{\textbf{Ablation of encoders, detectors and fusion} on THUMOS14-DVS (EvKinetics-700). Average mAP (\%) over tIoU 0.3--0.7; red arrows show the loss with respect to the full system. Rows with one encoder or one detector average over the choices kept; the best single detector is chosen on validation.}
  \label{tab:ablation}
  \small
  \setlength{\tabcolsep}{4pt}
  \begin{tabular}{@{}lc@{}}
    \toprule
    Variant & mAP \\
    \midrule
    Full system (4 encoders $\times$ 3 detectors, CQF) & \textbf{52.4} \\
    \midrule
    \emph{Encoders and detectors} & \\
    One encoder, three detectors   & 48.4\drop{4.0} \\
    One detector, four encoders    & 48.5\drop{3.9} \\
    Best single detector           & 44.4\drop{8.0} \\
    \midrule
    \emph{Fusion} & \\
    Soft-NMS instead of CQF        & 49.6\drop{2.8} \\
    NMS instead of CQF             & 44.7\drop{7.7} \\
    No fusion (union)              & 19.2\drop{33.2} \\
    \bottomrule
  \end{tabular}
\end{table}

\Cref{tab:ablation} analyzes the results of removing encoders or detectors from the architecture (\cref{fig:overview}) and changing the fusion strategy. Reducing EvQuorum to just one encoder, while keeping its three detectors in a block, reduces performance by 4.0 points, and keeping one detector with all four encoders costs 3.9 points, so both encoders and detectors contribute equally to diversity. Performance increases with the number of fused detectors, from 1 to all 12 in EvQuorum (\cref{tab:members}).

Without fusion, an action detected by multiple detectors is reported independently by each. These duplicate detections count as false positives, lowering precision. NMS removes duplicates by keeping only the highest-scoring detection of each action, but it still falls well below CQF (\cref{tab:ablation}), since it discards the other detectors' detections instead of averaging their start and end times. CQF also calibrates the scores before fusing them, so that each detector weighs the same regardless of its score scale~\cite{oksuz2023mocae} (full ablation in \supp{sec:supp-ablation}). Fusing just two detector blocks whose encoders differ in seed or in adaptation length improves performance by two to three points over the mean of the pair. Across the 66 detector pairs, the more two detectors disagree, the more their fusion gains~\cite{fort2019deep} (Spearman $\rho=0.90$ on THUMOS14-DVS; see \supp{sec:supp-diversity}). A deeper analysis showed that the four detector blocks find largely the same temporal actions, with a Jaccard overlap of 0.78 to 0.81, but differ in where they place boundaries and how they rank the detections.

\begin{table}[t]
  \centering
  \caption{\textbf{Number of detectors.} Average mAP (\%) over tIoU 0.3--0.7 on the test split (EvKinetics-700), mean over up to 25 random subsets per size; column 1 thus averages the twelve detectors and lies below the best one in \cref{tab:ablation}. Red arrows: drop versus twelve.}
  \label{tab:members}
  \footnotesize
  \setlength{\tabcolsep}{0pt}
  \renewcommand{\arraystretch}{1.15}
  \begin{tabular*}{\columnwidth}{@{\extracolsep{\fill}}lccccc@{}}
    \toprule
    & \multicolumn{5}{c}{Detectors fused by CQF} \\
    \cmidrule(l){2-6}
    Dataset & 1 & 2 & 4 & 8 & 12 \\
    \midrule
    THUMOS14-DVS    & 43.4\drop{9.0} & 47.3\drop{5.1} & 49.9\drop{2.5} & 51.5\drop{0.9} & \textbf{52.4} \\
    MultiTHUMOS-DVS & 26.6\drop{9.7} & 30.6\drop{5.7} & 33.3\drop{3.0} & 35.3\drop{1.0} & \textbf{36.3} \\
    \bottomrule
  \end{tabular*}
\end{table}

\begin{table}[t]
  \centering
  \caption{\textbf{Type of encoder pretraining.} mAP (\%) on THUMOS14-DVS; red arrows show the loss with respect to EvKinetics-700. Kinetics-400 (RGB) uses the public MC3-18~\cite{tran2018closer} with 3D kernels collapsed to 2D.}
  \label{tab:pretraining}
  \small
  \setlength{\tabcolsep}{3pt}
  \renewcommand{\arraystretch}{1.15}
  \resizebox{\columnwidth}{!}{%
  \begin{tabular}{@{}ll ccc@{}}
    \toprule
    Encoders pretrained with & Data & 0.3 & 0.5 & Avg. \\
    \midrule
    ImageNet~\cite{deng2009imagenet}          & RGB images   & 59.7\drop{7.0}  & 48.6\drop{7.3} & 45.8\drop{6.6} \\
    Kinetics-400~\cite{kay2017kinetics}       & RGB video    & 57.6\drop{9.1}  & 46.6\drop{9.3} & 43.7\drop{8.7} \\
    N-ImageNet~\cite{kim2021nimagenet}        & event images & 62.3\drop{4.4}  & 51.3\drop{4.6} & 48.0\drop{4.4} \\
    \midrule
    EvKinetics-400 (ours)                     & event video  & 66.2\drop{0.5}  & 54.3\drop{1.6} & 50.8\drop{1.6} \\
    EvKinetics-700 (ours)                     & event video  & \textbf{66.7}   & \textbf{55.9}  & \textbf{52.4} \\
    \bottomrule
  \end{tabular}}
\end{table}
Finally, we evaluate the effect of pretraining the encoders on event data rather than RGB data. As \Cref{tab:pretraining} shows, pretraining on
ImageNet or Kinetics-400 gives much lower results than pretraining on events (43.7\% mAP with Kinetics-400 vs.\ 50.8\% with EvKinetics-400).
Events give better results even when they come from still images. The best case is to pretrain on our EvKinetics, and as expected, the more clips, the better (50.8\% with EvKinetics-400 vs.\ 52.4\% with EvKinetics-700).

\subsection{Discussion}
\label{sec:analysis}

Temporal action detection can fail in three ways: 1) it can identify the correct action but predict start or end times that deviate too much from the annotations, resulting in a localization error~\cite{alwassel2018detad}; 2) it can detect an action where none exists, or miss an action by classifying it as background; or 3) it can assign the wrong action class. Among the top detections on THUMOS14-DVS, EvQuorum achieves 65.4\% true positives, compared with 58.3\% for the best individual detector (TriDet). This improvement mainly results from fewer localization errors. When several detectors find the same action, their predicted boundaries often differ slightly. CQF places the fused interval at the probability-weighted mean of these boundaries (\cref{eq:wbf}), allowing early and late predictions to compensate for each other. Background errors are also mitigated because detections produced by a single detector receive few votes and therefore lower fused scores. Finally, class errors decrease slightly, from 3.3\% to 3.1\% (see \supp{sec:supp-qualitative}).
Platt calibration maps every detector's output to a common scale, so the same fusion works independently of the detector used, thus making EvQuorum detector-agnostic: rescaling one detector's scores leaves CQF unchanged (see \supp{sec:supp-ablation}).

\section{Conclusion}
\label{sec:conclusion}

We show first that encoders pretrained on EvKinetics, the event version of Kinetics, outperform encoders pretrained on RGB videos or static event images, as in previous work. Second, we introduce Calibrated Quorum Fusion (CQF), which turns the temporal disagreement between detectors into evidence, and show its effectiveness in EvQuorum, a detector-agnostic and thus more generally applicable architecture. Some temporal action detectors achieve high scores on the datasets they were designed for but score considerably worse on others, while EvQuorum outperforms every single detector on all six benchmarks, including our newly introduced THUMOS14-DVS. Our results also show that the same videos become harder for TAD with the shorter, more specific and overlapping annotations of MultiTHUMOS, as average mAP drops from 52.4\% with THUMOS14 annotations to 36.3\%.

With THUMOS14-DVS and EvKinetics, our aim is to provide a TAD benchmark to foster research on temporal action understanding in event-based video and establish a common framework for evaluating future approaches, bridging the gap between frame-based and event-based temporal action detection.

Future work will address the short and overlapping actions that remain an open problem for EvQuorum, by plugging detectors designed for dense labels into CQF. We plan to improve EvQuorum further towards online detection to take advantage of the low latency of event cameras.

{
    \small
    \bibliographystyle{ieeenat_fullname}
    \bibliography{main}
}

\end{document}